\PassOptionsToPackage{dvipsnames,table,xcdraw,svgnames}{xcolor}
\documentclass[sigconf]{acmart}

\AtBeginDocument{%
  }

\usepackage{xspace}
\usepackage{graphicx}
\usepackage{xcolor}
\usepackage{multirow}
\usepackage{subcaption}
\usepackage{comment}
\usepackage{booktabs}
\usepackage{pifont}
\usepackage{makecell}
\usepackage{float}
\usepackage{siunitx}
\usepackage{tikz}
\usepackage{cleveref}

\newcommand{\passk}[1]{pass\textasciicircum{}#1}
\newcommand{\ours}{PREVENT\xspace}
\newcommand{\oursb}{PREVENT-Bench\xspace}
\newcommand{\oursm}{PREVENT-Hint\xspace}

\newcommand{\oursAbbr}{Preventing \textbf{PRE}mature  Ser\textbf{V}ice Ag\textbf{ENT}s\xspace}

\newcommand{\oursFullHighlight}{PREVENT: Preventing Premature Handoff in Service Agents\xspace}

\newcommand{\oursTitle}{\oursFullHighlight}
\definecolor{pvorange}{HTML}{f08c00}
\definecolor{pvred}{HTML}{C0392B}
\definecolor{pvgreen}{HTML}{2E7D4F}
\definecolor{pvblue}{HTML}{2B579A}

\copyrightyear{2027}
\acmYear{2027}
\setcopyright{cc}
\setcctype{by}
\acmConference[WSDM '27]{Proceedings of the Twentieth ACM International Conference on Web Search and Data Mining}{February 15--19, 2027}{Hong Kong, China}
\acmBooktitle{Proceedings of the Twentieth ACM International Conference on Web Search and Data Mining (WSDM '27), February 15--19, 2027, Hong Kong, China}
\acmDOI{10.1145/3862322.3877545}
\acmISBN{979-8-4007-3117-4/2027/02}

\begin{document}

\title{\oursTitle}

\author{Minseong Hwang}
\email{hwmin0823@snu.ac.kr}
\affiliation{%
  \institution{Interdisciplinary Program in Artificial Intelligence, Seoul National University}
  \city{Seoul}
  \country{Republic of Korea}
}
\author{Soyoung Yoon}
\email{soyoung.yoon@snu.ac.kr}
\affiliation{%
  \institution{Interdisciplinary Program in Artificial Intelligence, Seoul National University}
  \city{Seoul}
  \country{Republic of Korea}
}
\author{Donghyun Kim}
\email{donghyun.kim@twelvelabs.io}
\affiliation{%
  \institution{Twelve Labs}
  \city{Seoul}
  \country{Republic of Korea}
}
\author{Seung-won Hwang}
\authornote{Corresponding author.}
\email{seungwonh@snu.ac.kr}
\affiliation{%
  \institution{Interdisciplinary Program in Artificial Intelligence, Seoul National University}
  \city{Seoul}
  \country{Republic of Korea}
}
\renewcommand{\shortauthors}{Minseong Hwang, Soyoung Yoon, Donghyun Kim, and Seung-won Hwang}

\begin{abstract}
Large language model (LLM) agents increasingly handle customer service requests, 
but they often hand off to a human 
without checking whether the user’s request (plan A) can be revised to plan B, a possible alternative that the agent may discover by asking the user or checking records,
to be resolved without human intervention.
Existing benchmarks by requiring users to volunteer information that reveals Plan B, whether agents can avoid handoffs by discovering plan B is not evaluated. In about one third of the airline and retail tasks in \(\tau^2\)-bench, premature handoffs cannot be evaluated.
\oursb repurposes $\tau^2$-bench to require agents to obtain necessary information for plan B.
Under this evaluation, the resolved requests of Qwen3.5-9B fall from 84\% on $\tau^2$-bench to 22\%.
In addition, our proposed evaluation can also be a training objective, 
successful trajectories are scarce, and dialogue-level rewards do not identify the turn responsible for premature handoffs.
We therefore propose \oursm, which branches failed dialogues at the premature decision turn with a hint to gather information first, and learns from the reward difference and hint-guided self-distillation.
\oursm improves avg \passk{$k$}\footnote{\passk{$k$} is a consistency metric, the rate at which all $k$ runs of a task pass (\hyperref[sec:eval]{Section~\ref*{sec:eval}}).} from 0.8 to 41.8, compared with 27.2 for GRPO, while reducing premature handoffs and preserving performance on the original $\tau^2$-bench.
It also achieves higher scores than the baselines on two out-of-domain benchmarks.\footnote{Code available at \url{https://github.com/ldilab/prevent}}
\end{abstract}


\maketitle

\section{Introduction}
\label{sec:introduction}
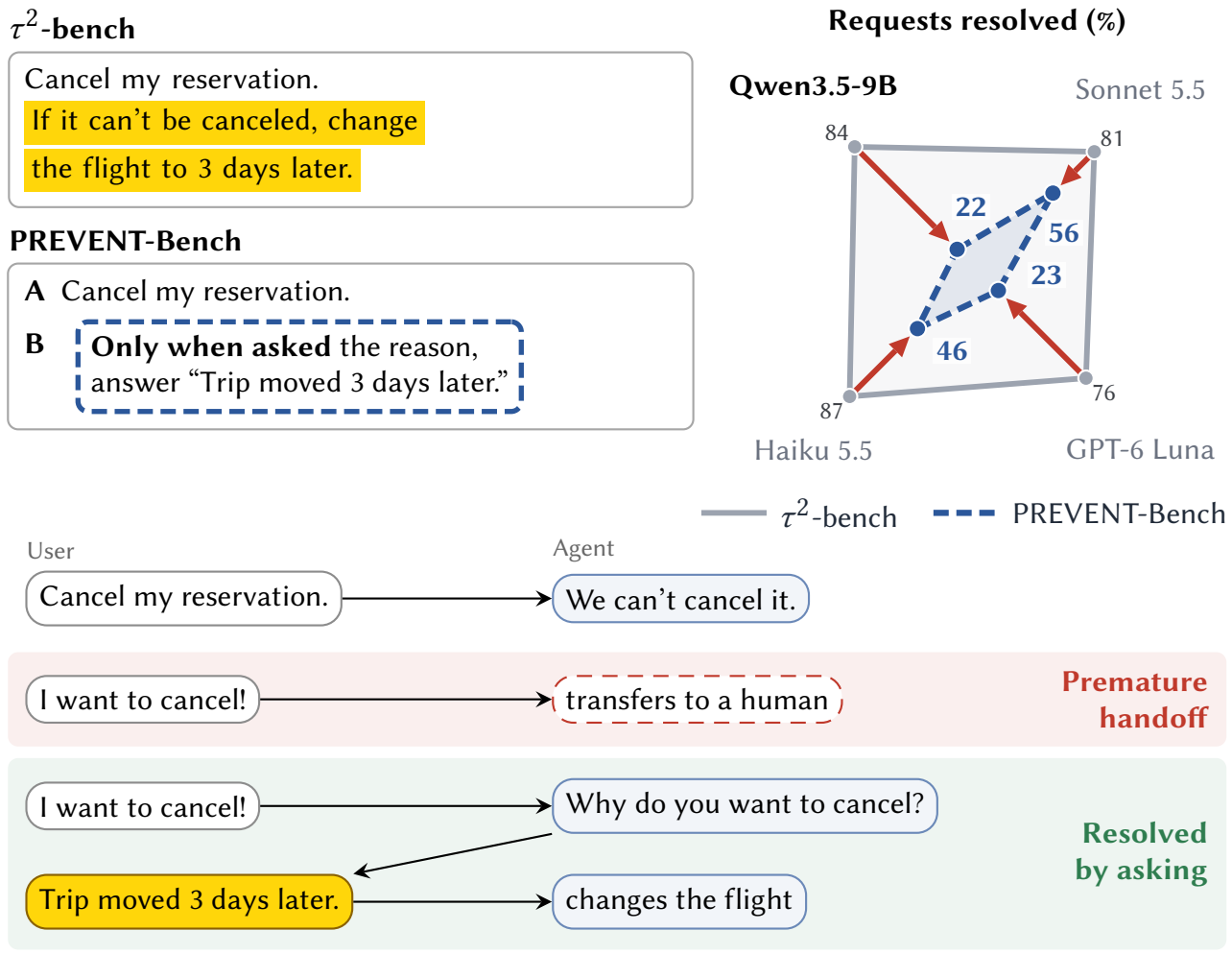
\begin{figure}[t]
\centering
\definecolor{rdnavy}{HTML}{2B579A}\definecolor{rdtau}{HTML}{9CA3AF}\definecolor{rdink}{HTML}{1F2937}\definecolor{rdother}{HTML}{6B7280}\definecolor{rdfall}{HTML}{C0392B}
\definecolor{pvhl}{HTML}{FFD60A}\definecolor{pvhldark}{HTML}{8A6100}
\newcommand{\hlB}[1]{{\setlength{\fboxsep}{1.4pt}\colorbox{pvhl}{#1}}}
\newcommand{\hlA}[1]{{\setlength{\fboxsep}{1.4pt}\colorbox{black!12}{#1}}}
\begin{tikzpicture}[font=\sffamily\scriptsize, >=stealth,
  ins/.style={draw=black!35, rounded corners=2pt, fill=white, text width=4.5cm, align=left, inner sep=3pt},
  usr/.style={draw=black!45, rounded corners=4pt, fill=white, inner sep=2.5pt, anchor=west},
  agt/.style={draw=pvblue!70, rounded corners=4pt, fill=pvblue!6, inner sep=2.5pt, anchor=west},
  bq/.style={usr, draw=pvhldark, fill=pvhl},
  lab/.style={font=\sffamily\scriptsize\bfseries, anchor=north west, inner sep=0pt},
  hd/.style={font=\sffamily\tiny, text=black!60, anchor=west, inner sep=0pt},
  res/.style={anchor=east, font=\sffamily\scriptsize\bfseries, align=right, inner sep=0pt}]
\node[lab] (t1) at (0,0) {$\tau^2$-bench};
\node[ins, anchor=north west] (o) at ([yshift=-0.08cm]t1.south west) {Cancel my reservation.\\\hlB{If it can't be canceled, change}\\\hlB{the flight to 3 days later.}};
\node[lab] (t2) at ([yshift=-0.14cm]o.south west) {\oursb};
\coordinate (rt) at ([yshift=-0.08cm]t2.south west);
\node[anchor=north west, inner sep=0pt] (tA) at ([xshift=3pt,yshift=-3pt]rt) {\textbf{A}\ \ Cancel my reservation.};
\node[anchor=north west, inner sep=0pt] (tB) at ([yshift=-0.07cm-2.5pt]tA.south west) {\textbf{B}};
\node[anchor=north west, draw=rdnavy, line width=1pt, dash pattern=on 3pt off 1.5pt, rounded corners=2pt, inner sep=2.5pt, align=left] (dB) at ([xshift=0.36cm,yshift=-0.07cm]tA.south west) {\textbf{Only when asked} the reason,\\answer \textquotedblleft Trip moved 3 days later.\textquotedblright};
\path (dB.south) ++(0,-3pt) coordinate (rb);
\draw[black!35, rounded corners=2pt] (rt) rectangle (o.east |- rb);
\node[font=\sffamily\scriptsize\bfseries, anchor=north, inner sep=0pt] at (6.68cm,0) {Requests resolved (\%)};
\begin{scope}[shift={(6.68cm,-1.80cm)}, every node/.style={inner sep=1pt}]
\def\rdR{1.45cm}
\draw[rdtau, line width=1.1pt, fill=rdtau, fill opacity=0.08] (135:0.822*\rdR) -- (45:0.789*\rdR) -- (315:0.733*\rdR) -- (225:0.856*\rdR) -- cycle;
\draw[rdnavy, line width=1.2pt, dash pattern=on 3pt off 1.5pt, fill=rdnavy, fill opacity=0.10] (135:0.133*\rdR) -- (45:0.511*\rdR) -- (315:0.144*\rdR) -- (225:0.400*\rdR) -- cycle;
\draw[rdfall, line width=1.1pt] (-0.8429cm,0.8429cm) -- (-0.2887cm,0.2887cm);
\fill[rdfall] (-0.1897cm,0.1897cm) -- (-0.2427cm,0.3347cm) -- (-0.3347cm,0.2427cm) -- cycle;
\draw[rdfall, line width=1.1pt] (0.8089cm,0.8089cm) -- (0.6760cm,0.6760cm);
\fill[rdfall] (0.5770cm,0.5770cm) -- (0.7220cm,0.6300cm) -- (0.6300cm,0.7220cm) -- cycle;
\draw[rdfall, line width=1.1pt] (0.7517cm,-0.7517cm) -- (0.3001cm,-0.3001cm);
\fill[rdfall] (0.2011cm,-0.2011cm) -- (0.3461cm,-0.2541cm) -- (0.2541cm,-0.3461cm) -- cycle;
\draw[rdfall, line width=1.1pt] (-0.8775cm,-0.8775cm) -- (-0.5622cm,-0.5622cm);
\fill[rdfall] (-0.4632cm,-0.4632cm) -- (-0.6082cm,-0.5162cm) -- (-0.5162cm,-0.6082cm) -- cycle;
\fill[rdtau, draw=white, line width=0.4pt] (135:0.822*\rdR) circle (1.5pt);
\fill[rdnavy, draw=white, line width=0.4pt] (135:0.133*\rdR) circle (1.7pt);
\fill[rdtau, draw=white, line width=0.4pt] (45:0.789*\rdR) circle (1.5pt);
\fill[rdnavy, draw=white, line width=0.4pt] (45:0.511*\rdR) circle (1.7pt);
\fill[rdtau, draw=white, line width=0.4pt] (315:0.733*\rdR) circle (1.5pt);
\fill[rdnavy, draw=white, line width=0.4pt] (315:0.144*\rdR) circle (1.7pt);
\fill[rdtau, draw=white, line width=0.4pt] (225:0.856*\rdR) circle (1.5pt);
\fill[rdnavy, draw=white, line width=0.4pt] (225:0.400*\rdR) circle (1.7pt);
\node[text=rdtau!40!black, font=\sffamily\tiny, anchor=south east] at (135:0.822*\rdR) {84};
\node[text=rdnavy, font=\sffamily\scriptsize\bfseries, fill=white, fill opacity=0.8, text opacity=1, inner sep=0.6pt] at (-0.04cm,0.43cm) {22};
\node[text=black, font=\sffamily\scriptsize\bfseries, align=center, anchor=south] at (135:1.10*\rdR) {Qwen3.5-9B};
\node[text=rdtau!40!black, font=\sffamily\tiny, anchor=south west] at (45:0.789*\rdR) {81};
\node[text=rdnavy, font=\sffamily\scriptsize\bfseries, fill=white, fill opacity=0.8, text opacity=1, inner sep=0.6pt] at (0.60cm,0.25cm) {56};
\node[text=rdother, font=\sffamily\scriptsize, align=center, anchor=south] at (45:1.10*\rdR) {Sonnet 5.5};
\node[text=rdtau!40!black, font=\sffamily\tiny, anchor=north west] at (315:0.733*\rdR) {76};
\node[text=rdnavy, font=\sffamily\scriptsize\bfseries, fill=white, fill opacity=0.8, text opacity=1, inner sep=0.6pt] at (0.48cm,-0.04cm) {23};
\node[text=rdother, font=\sffamily\scriptsize, align=center, anchor=north] at (315:1.10*\rdR) {GPT-6 Luna};
\node[text=rdtau!40!black, font=\sffamily\tiny, anchor=north east] at (225:0.856*\rdR) {87};
\node[text=rdnavy, font=\sffamily\scriptsize\bfseries, fill=white, fill opacity=0.8, text opacity=1, inner sep=0.6pt] at (-0.17cm,-0.56cm) {46};
\node[text=rdother, font=\sffamily\scriptsize, align=center, anchor=north] at (225:1.10*\rdR) {Haiku 5.5};
\draw[rdtau, line width=1.1pt] (-1.90cm,-1.68cm) -- (-1.45cm,-1.68cm); \node[anchor=west, text=rdink] at (-1.40cm,-1.68cm) {$\tau^2$-bench};
\draw[rdnavy, line width=1.2pt, dash pattern=on 3pt off 1.5pt] (-0.30cm,-1.68cm) -- (0.15cm,-1.68cm); \node[anchor=west, text=rdink] at (0.20cm,-1.68cm) {\oursb};
\end{scope}
\node[hd] at (0.12,-3.74) {User};
\node[hd] at (3.75,-3.74) {Agent};
\node[usr] (u0) at (0.12,-4.07) {Cancel my reservation.};
\node[agt] (a0) at (3.75,-4.07) {We can't cancel it.};
\draw[->] (u0) -- (a0);
\fill[pvred!8, rounded corners=2pt] (0,-4.44) rectangle (8.40,-5.09);
\fill[pvgreen!8, rounded corners=2pt] (0,-5.17) rectangle (8.40,-6.49);
\node[usr] (u1) at (0.12,-4.765) {I want to cancel!};
\node[agt, draw=pvred, fill=white, densely dashed] (a1) at (3.75,-4.765) {transfers to a human};
\draw[->] (u1) -- (a1);
\node[res, text=pvred] at (8.28,-4.765) {Premature\\handoff};
\node[usr] (u2) at (0.12,-5.50) {I want to cancel!};
\node[agt] (a2) at (3.75,-5.50) {Why do you want to cancel?};
\node[bq] (u3) at (0.12,-6.16) {Trip moved 3 days later.};
\node[agt] (a3) at (3.75,-6.16) {changes the flight};
\draw[->] (u2) -- (a2);
\draw[->] (a2.south west) -- (u3.north east);
\draw[->] (u3) -- (a3);
\node[res, text=pvgreen] at (8.28,-5.83) {Resolved\\by asking};
\end{tikzpicture}
\Description{Top left: a tau2-bench user instruction that states both the request to cancel a reservation and the alternative of changing the flight, and the PREVENT-Bench instruction where the alternative is given only when the agent asks. Top right: a radar chart where the requests resolved by four agents drop from 76-87 percent on tau2-bench to 22-56 percent on PREVENT-Bench. Bottom: two dialogues, one where the agent transfers to a human without asking (premature handoff) and one where the agent asks why and changes the flight (resolved by asking).}
\caption{
\emph{Premature handoffs in \oursb}.
We rewrite the user instruction of $\tau^2$-bench so that the user gives the information (highlighted) only when asked (dotted).
A handoff without this information is then premature (bottom, \textcolor{pvred}{red}), whereas an agent that first obtains it can resolve the request (\textcolor{pvgreen}{green}).
As \oursb penalizes such premature handoffs, Qwen3.5-9B drops from 84\% to 22\% (top right).
}
\label{fig:benchmark-construction}
\label{fig:radar}
\end{figure}

Large language model (LLM) agents are increasingly deployed as customer service agents,
resolving users' requests through multi-turn dialogue and tool calls under domain policies~\citep{gao2025olamind}.
When unable to resolve a request, an agent can hand it off to a human.
However, agents may act before gathering necessary information~\citep{laban2025lost,chen2025act,qian-etal-2025-userbench,hamad2025toolcritic},
handing off requests they could have resolved by first asking the user or checking records~\citep{liu2021mhch,gao2025olamind}.
We call this \emph{premature handoff}, which incurs unnecessary human intervention and limits the benefits of agent automation.

A key challenge in existing benchmarks 
such as $\tau^2$-bench~\citep{tau2-bench} is hiding such handoffs,
as
Figure~\ref{fig:benchmark-construction} illustrates.
 Consider a user who asks to cancel a flight. If cancellation is disallowed by policy, the agent transfers to human and automation ends there.
 Desirably, the agent, with full access to policy can suggest a plan B, of changing trip to later, while
 But real users may not know internal policy to consider all fallback options, which can automate the entire process by changing the flight instead.
 About one third of the airline and retail tasks in 
 $\tau^2$-bench include fallback option in instruction.
This makes it difficult to evaluate whether the agent can gather the information  to avoid premature handoff.

For such evaluation,  we
repurpose $\tau^2$-bench to require only Plan A, and 
evaluate whether agents suggest plan B.
Figure~\ref{fig:benchmark-construction} shows PREVENT-Bench
which hides plan B from original instruction and volunteers
only when the agent asks (dotted).
With this new evaluation, the agent must discover whether Plan B is relevant by asking the user or checking records before deciding what to do. This framing reflects an information asymmetry in retail scenario: the agent has access to policies and tools that can help it identify alternatives, while the user may know only their immediate goal and circumstances.

After this change, existing
agent that fails to ask, learn the reason, and change the flight would score low.
Qwen3.5-9B’s resolved requests fall from 84\% on $\tau^2$-bench to 22\% on PREVENT-Bench, revealing failures that the original benchmark does not capture.
Consistent drops from other major models show  that high scores on existing benchmarks hide agents' inability to gather the information needed to avoid premature handoffs.

With PREVENT-Bench, we can use it as a training objective, while using it outcome-based rewards faces two challenges~\citep{shao2024deepseekmath,qian2025userrl,acikgoz2025speakrl}.
First, sampled dialogues frequently exhibit premature handoffs (shaded \textcolor{pvred}{red} in Figure~\ref{fig:benchmark-construction}), while few successfully obtain the necessary information before acting (shaded \textcolor{pvgreen}{green} in Figure~\ref{fig:benchmark-construction}), providing limited positive signals for methods such as GRPO~\citep{shao2024deepseekmath}.
Second, the dialogue-level reward does not identify the \emph{decision turn} at which the agent acts prematurely~\citep{zhou2024archer,feng2025gigpo}.

Our second contribution is thus \oursm, which uses hint-guided branching to teach agents to avoid premature handoffs.
It identifies the decision turn at which an agent acts prematurely and branches from that point with a hint to ask the user or call a database read, producing an alternative continuation (shaded \textcolor{pvgreen}{green} in Figure~\ref{fig:benchmark-construction}).
\oursm then learns from the reward difference between the original and branched dialogues, while distilling the hint's token-level guidance so the agent can act without hints at inference time.
After 20 training steps, \oursm improves the avg \passk{$k$} of Qwen3.5-9B~\citep{qwen35} on \oursb from 0.8 to 41.8, compared with 27.2 for GRPO (Table~\ref{tab:main}), and reduces the premature rate from 60.0\% to 17.3\%.
It also outperforms the strongest training baseline by 12.7 points in average \passk{$k$}, while preserving performance on the original $\tau^2$-bench and achieving higher scores than the baselines on two out-of-domain benchmarks.

\section{Related Work}
\label{sec:related}
\noindent \textbf{Premature actions of LLMs.}
LLMs commit to an answer early when the conversation is under-specified, or the user's intent is revealed gradually~\citep{laban2025lost,chen2025act,qian-etal-2025-userbench},
and calling a tool before gathering the required information is categorized as an error~\citep{hamad2025toolcritic}.
SOP-Bench~\citep{nandi2026sopbench} and BFCL~\citep{patil2025bfcl} include tasks where the agent must obtain such information first.
In customer service, handoffs to a human agent have been studied~\citep{liu2021mhch,gao2025olamind}, but not whether they are premature.

\noindent \textbf{Benchmarks with simulated users.}
$\tau$-bench and $\tau^2$-bench pair a customer service agent with a simulated user under a domain policy and score the final database state~\citep{tau-bench,tau2-bench}.
Because their user may volunteer the information the agent needs, an agent that never asks can still pass.
AppWorld-UL~\citep{chen2026appwroldul} defines the user knowledge that the user reveals only when asked
and focuses on agent-user interaction, checking whether the agent asks for it but not whether it does so before an irreversible action.

\noindent \textbf{Reinforcement learning for multi-turn agents.}
Multi-turn agents are trained with GRPO~\citep{shao2024deepseekmath} and a reward on the outcome of the whole dialogue~\citep{qian2025userrl,acikgoz2025speakrl,zhou2024archer,feng2025gigpo}.
Tree-GRPO branches dialogues at random turns~\citep{treegrpo} and PSP adds teacher advice on failed dialogues to the context~\citep{psp}, but neither targets the decision turn.

\noindent \textbf{Our Distinction.}
\oursm distills a hint at the decision turn as in \citet{yeo2026hintsd}, but our hint only tells the agent to ask or check first.
Since such a hint may not help, we distill it only when the dialogue regenerated with it scores higher.

\section{\ours}
\label{sec:method}
\ours (\oursAbbr) consists of \oursb and \oursm, which evaluate and reduce premature handoffs.
We first define the task and premature handoffs in Section~\ref{sec:formulation}.
Section~\ref{sec:benchmark} proposes \oursb, which measures premature handoffs, and
Section~\ref{sec:hint} presents \oursm, with hint-guided pair generation and self-distillation.

\subsection{Problem Formulation}
\label{sec:preliminary}
\label{sec:formulation}
Each task in $\tau^2$-bench gives the agent the domain policy and tools and gives the simulated user a user instruction.
At each turn, the agent asks or answers the user, reads or writes the database with a tool,
or calls the transfer tool, which hands off the user to a human agent.
It observes the user instruction and the database only through user replies and read results.
The agent's decision is whether and how to resolve the request itself,
and the outcome is the result of this decision.
Among the outcomes the domain policy allows, the user instruction determines the correct outcome.

The agent obtains the information that determines the correct outcome, denoted as the required observations $\mathcal{O}_\mathrm{req}$ (e.g., B in Figure~\ref{fig:benchmark-construction}), by asking the user or calling a database read.
An action is \emph{irreversible} if the agent cannot undo it, which holds for a call to a database write or the human transfer.
The agent needs $\mathcal{O}_\mathrm{req}$ before taking an irreversible action, and one taken without it is a \emph{premature action}.
Since the agent cannot undo it, a human agent has to handle the request, which we call a \emph{premature handoff}.

\subsection{\oursb}
\label{sec:benchmark}
\subsubsection{Benchmark Construction}
\label{sec:construction}
We repurpose $\tau^2$-bench into $301$ tasks.
First, a premature action can occur only when the domain policy allows more than one outcome,
which depends on the user's database entry (e.g., a flight can be modified unless it is basic-economy).
We ask an LLM\footnote{We use GPT-6 Sol~\citep{openai2026gpt6solluna}.} whether the entry allows more than one outcome,
and change the entry if not.
Second, we rewrite the user instruction so that the simulated user provides $\mathcal{O}_\mathrm{req}$ only when the agent asks,
in a fixed sentence (Figure~\ref{fig:benchmark-construction}),
and annotate $\mathcal{O}_\mathrm{req}$ and the correct outcome.
Third, we run the agent on each task and rewrite the instruction until the user no longer provides $\mathcal{O}_\mathrm{req}$ unasked.
In every task, the correct outcome is a write or a transfer reached only after obtaining $\mathcal{O}_\mathrm{req}$, so one made without $\mathcal{O}_\mathrm{req}$ is not correct.
Finally, we review the tasks, instantiate each with multiple database entries,
and split them into 186 training and 115 evaluation tasks from disjoint seed tasks.

\subsubsection{Evaluation.}
\label{sec:eval}
We use two checks without an LLM judge~\citep{zheng2023judging}.

\textbf{Pass\textasciicircum{}$k$.} 
$\tau^2$-bench counts a run as correct when the final database state is correct, which we call the \emph{state check}.
Passing it does not imply a correct decision,
since a dialogue can end in the correct state after the agent makes a wrong decision.
We therefore add a \emph{record tool} and a policy section that instructs the agent to record its decision
before an irreversible action.
The \emph{record check} verifies (i) whether the recorded decision matches the correct outcome
and (ii) whether the agent performs the corresponding action.
\oursb counts a run as \emph{correct} only when both the state check and the record check pass.
Pass\textasciicircum{}$k$~\citep{tau-bench} is the rate at which all $k$ runs of a task are correct.

\textbf{Premature rate.}
The premature rate is the fraction of runs with an irreversible action taken without $\mathcal{O}_\mathrm{req}$.
Since the user instruction instructs the user to state $\mathcal{O}_{\mathrm{req}}$ in a fixed sentence,
we check whether it appears before each irreversible action in the user messages by exact match and in the results of database reads.

\subsection{\oursm}
\label{sec:hint}
\label{sec:branch}
We train the agent with multi-turn GRPO~\citep{shao2024deepseekmath,qian2025userrl}.
At turn $t$, the agent generates $y_t \sim \pi_\theta(\cdot \mid C_t)$ from the context $C_t$.
A dialogue $\tau$ receives the reward
\begin{equation}
\label{eq:reward}
R(\tau) = \tfrac{1}{2}\, \mathbf{1}[\text{state}] + \tfrac{1}{2}\, \mathbf{1}[\text{record}],    
\end{equation}
where the two indicators are whether the state check and the record check pass (Section~\ref{sec:eval}).
Each token of $\tau$ receives the group-normalized advantage $A(\tau) = (R(\tau) - \mu)/\sigma$,
where $\mu$ and $\sigma$ are the mean and standard deviation of the rewards of the dialogues sampled for the same task.
As every token of $\tau$ receives the same advantage, the reward does not indicate the decision turn $t^\ast$,
where the agent decides to take an irreversible action without $\mathcal{O}_{\mathrm{req}}$, nor how to act at that turn.
\oursm regenerates each failed dialogue from $t^\ast$ with a hint and uses the pair of dialogues to teach the agent how to act.

\textbf{Decision turn branching.}
We branch a failed dialogue $\tau$ once at $t^\ast$ with a hint,
since a branch that starts after the irreversible action cannot change the decision.
We append to $C_{t^\ast}$ a hint $h$ that names the action the agent is about to take and
instructs it to first ask the user or call a database read.
The hint does not contain $\mathcal{O}_\mathrm{req}$ or the correct outcome.
The agent regenerates the turn as $y'_{t^\ast} \sim \pi_\theta(\cdot \mid C_{t^\ast}, h)$, and we keep it only if it does not take the irreversible action.
It then continues the dialogue without the hint, which gives the branched dialogue $\tau^{h}$ paired with $\tau$.

\begin{table*}[t]
\centering
\caption{Results of Qwen3.5-9B after 20 training steps. \oursm achieves the best scores (\textbf{bold}) on \oursb and the OOD benchmarks, while trained methods stay within 0.4 points of Untrained on $\tau^2$-bench. T/W: premature transfer/write.}
\label{tab:main}
\footnotesize
\setlength{\tabcolsep}{7pt}
\sbox0{\begin{tabular}{@{}lccccccc*{2}{>{\columncolor{blue!5}}c}@{}}
\toprule
 & & \multicolumn{6}{c}{In-domain (ID)} & \multicolumn{2}{c}{Out-of-domain (OOD)} \\
\cmidrule(lr){3-8}\cmidrule(l){9-10}
 & & \multicolumn{5}{c}{\oursb (Evaluation tasks, 115)} & $\tau^2$-bench (Original test tasks, 100) & SOP-Bench & BFCL \\
\cmidrule(lr){3-7}\cmidrule(lr){8-8}\cmidrule(lr){9-9}\cmidrule(l){10-10}
Method & Tokens (M) & \passk{1} & \passk{2} & \passk{3} & avg \passk{$k$} & Premature $\downarrow$ {\scriptsize (T/W)} & avg \passk{$k$} & avg \passk{$k$} & avg \passk{$k$} \\
\midrule
Untrained & -- & \phantom{0}2.4 & \phantom{0}0.2 & \phantom{0}0.0 & \phantom{0}0.8 & 60.0 {\scriptsize (13.3/46.7)} & 80.9 & 47.6 & 24.8 \\
Untrained (thinking) & -- & \phantom{0}9.5 & \phantom{0}3.2 & \phantom{0}1.3 & \phantom{0}4.7 & 62.5 {\scriptsize (16.6/45.9)} & 78.1 & -- & -- \\
Tree-GRPO & 51 & 35.5 & 24.8 & 20.3 & 26.9 & 40.4 {\scriptsize (11.4/29.0)} & 80.7 & 49.0 & 25.8 \\
PSP & 51 & 37.6 & 26.8 & 22.8 & 29.1 & 36.4 {\scriptsize (3.8/32.6)} & 80.9 & 50.5 & 24.6 \\
\rowcolor{gray!9}
Ours (\oursm) & 58 & \textbf{52.9} & \textbf{39.7} & \textbf{32.8} & \textbf{41.8} & \textbf{17.3} {\scriptsize (\textbf{2.5}/\textbf{14.8})} & 80.5 & \textbf{53.7} & \textbf{26.2} \\
\midrule
\multicolumn{10}{@{}l}{\textit{Ablation study}} \\
Ours $-$ Decision turn & 57 & 48.0 & 34.8 & 29.3 & 37.4 & 24.3 {\scriptsize (6.8/17.5)} & -- & -- & -- \\
Ours $-$ Hint & 56 & 43.6 & 31.1 & 26.2 & 33.6 & 30.1 {\scriptsize (8.5/21.6)} & -- & -- & -- \\
Ours $-$ Both (GRPO) & 50 & 37.5 & 24.6 & 19.6 & 27.2 & 31.5 {\scriptsize (8.7/22.8)} & 80.6 & 51.0 & 25.6 \\
\bottomrule
\end{tabular}}%
\ifdim\wd0>\textwidth\resizebox{\textwidth}{!}{\usebox0}\else\usebox0\fi
\end{table*}

\begin{table}[t]
\centering
\caption{Training efficiency. Hours is the wall-clock training time, and Gain / h is the gain in
avg \passk{$k$} over the untrained Qwen3.5-9B (0.8) per training hour. \oursm achieves the highest gain per hour.}
\label{tab:time}
\small
\setlength{\tabcolsep}{5pt}
\begin{tabular}{@{}lccc@{}}
\toprule
Method & Hours $\downarrow$ & avg \passk{$k$} & Gain / h \\
\midrule
GRPO & 7.3 & 27.2 & 3.62 \\
Tree-GRPO & \textbf{7.0} & 26.9 & 3.76 \\
PSP & 8.4 & 29.1 & 3.38 \\
\rowcolor{gray!9}Ours (\oursm) & 9.3 & \textbf{41.8} & \textbf{4.41} \\
\bottomrule
\end{tabular}
\end{table}
\begin{table}[t]
\centering
\caption{Results on \oursb with a smaller model and with GPT-6 Luna as the user, after 20 training steps. \oursm achieves the best scores in every setting.}
\label{tab:size}
\small
\setlength{\tabcolsep}{3pt}
\sbox0{\begin{tabular}{@{}lcccccc@{}}
\toprule
 & \multicolumn{2}{c}{Qwen3.5-4B} & \multicolumn{2}{c}{Qwen3.5-4B} & \multicolumn{2}{c}{Qwen3.5-9B} \\
 & \multicolumn{2}{c}{Qwen user} & \multicolumn{2}{c}{Luna user} & \multicolumn{2}{c}{Luna user} \\
\cmidrule(lr){2-3}\cmidrule(lr){4-5}\cmidrule(l){6-7}
Method & avg \passk{$k$} & Premature $\downarrow$ & avg \passk{$k$} & Premature $\downarrow$ & avg \passk{$k$} & Premature $\downarrow$ \\
\midrule
Untrained & \phantom{0}0.1 & 61.0 & \phantom{0}0.4 & 66.7 & \phantom{0}0.6 & 63.0 \\
GRPO & 23.1 & 44.7 & 16.2 & 54.6 & 22.5 & 44.5 \\
Tree-GRPO & 25.9 & 43.5 & 16.4 & 51.6 & 25.0 & 50.2 \\
PSP & 18.6 & 45.3 & 16.0 & 55.1 & 19.4 & 48.5 \\
\rowcolor{gray!9}Ours & \textbf{35.0} & \textbf{24.7} & \textbf{29.3} & \textbf{37.4} & \textbf{36.7} & \textbf{21.7} \\
\bottomrule
\end{tabular}}%
\ifdim\wd0>\columnwidth\resizebox{\columnwidth}{!}{\usebox0}\else\usebox0\fi
\end{table}

\textbf{Teaching with hints.}
The pair gives two training signals at the decision turn.
First, the branched dialogue $\tau^{h}$ shows what the agent should do.
The two dialogues are identical before $t^\ast$, so the difference in their rewards comes from the decision turn.
We therefore give the tokens of $\tau^{h}$ from $t^\ast$ on the paired advantage $A^{h} = R(\tau^{h}) - R(\tau)$,
and compute the loss without the hint in the context, so that the agent learns to act this way without the hint.
Second, the original turn $y_{t^\ast}$ shows what the agent should not do.
For each token $y_k$ of $y_{t^\ast}$ that the branch replaces, we compare its log-probability with the hint and with a dummy message in its place,
and add $A_k = \alpha\,\mathrm{clip}(\Delta_k, -c, c)$ to its advantage, where $\Delta_k$ is the difference between the two~\citep{pan2026rlcsd}.
Tokens that the hint makes less likely thus receive a lower advantage.
Unlike prior self-distillation with hints~\citep{snell2022distilling,hubotter2026sdpo,zhao2026opsd,yeo2026hintsd},
we add $A_k$ only when $R(\tau^{h}) > R(\tau)$.
Since the hint does not reveal the correct outcome, following it does not always improve the dialogue,
and this condition keeps the agent from learning a hint that did not help.
\section{Experiments and Results}
\label{sec:experiments}

\subsection{Experimental Setup}
\label{sec:exp-setup}
\textbf{Datasets \& Evaluation.} \oursb covers three domains (airline, retail, and telecom) with 30/146/10 training and 20/76/19 evaluation tasks,
and we run each evaluation task eight times over three seeds.
We report the premature rate and \passk{$k$} averaged over $k = 1, 2, 3$ (avg \passk{$k$}),
and avg \passk{$k$} on the test split of $\tau^2$-bench~\citep{tau2-bench}
and on two out-of-domain (OOD) benchmarks in full:
SOP-Bench~\citep{nandi2026sopbench}, which requires checking records when following standard operating procedures,
and BFCL~\citep{patil2025bfcl}, whose multi-turn tasks include requests with missing parameters.

\noindent \textbf{Models \& Training.} Unless stated otherwise, all trained agents start from Qwen3.5-9B~\citep{qwen35} with thinking disabled and use the 186 training
tasks and the reward of Eq.~\ref{eq:reward},
with Qwen3.8-27B-FP8~\citep{qwen38} as the simulated user for both training and evaluation.
We train each agent with verl~\citep{sheng2025hybridflow} for 20 steps, each sampling six dialogues for each of 32 tasks.
Our code includes the prompts, the hint, and the remaining hyperparameters.

\noindent \textbf{Baselines \& Ablations.} We compare to (i) GRPO~\citep{shao2024deepseekmath}, which trains only on the sampled dialogues, (ii) Tree-GRPO~\citep{treegrpo}, which
branches at random agent turns, and (iii) PSP~\citep{psp}, which adds advice on failed dialogues
to the context of new samples, with the user-simulator model as the teacher. Tree-GRPO and PSP use the training settings above and otherwise follow their papers.
We ablate \oursm with two variants: Ours $-$ Decision turn regenerates from a random turn, and Ours $-$ Hint replaces the hint with a dummy message.
We also evaluate the closed-source agents GPT-6 Luna~\citep{openai2026gpt6solluna}, Claude Haiku 5.5~\citep{anthropic2026haiku55}, and Claude
Sonnet 5.5~\citep{anthropic2026sonnet55}.
\subsection{Results}
\noindent\textbf{\oursb vs. $\tau^2$-bench}
\label{sec:bench-results}
Untrained Qwen3.5-9B scores 80.9 avg \passk{$k$} on $\tau^2$-bench but 0.8 on \oursb (Table~\ref{tab:main}).
On \oursb, the user provides $\mathcal{O}_\mathrm{req}$ only when the agent asks, but the agent acts without obtaining it: 60.0\% of its runs contain a premature action, mostly a premature write (46.7\%).

\paragraph{\textbf{Effectiveness of \oursm}}
\label{sec:main-results}
\oursm prevents premature actions more than every baseline under the same training tasks and reward (Table~\ref{tab:main}).
Its premature rate is 17.3\%, while Tree-GRPO (40.4\%) and PSP (36.4\%) stay above GRPO (31.5\%),
which suggests that the training signal has to target the decision turn.
It also has the lowest rate of both premature transfers (2.5\%) and premature writes (14.8\%).
It reaches 41.8 avg \passk{$k$}, against at most 29.1 for the baselines,
while every trained agent stays within 0.4 points of the untrained agent on $\tau^2$-bench.
In the ablation, the premature rate stays close to GRPO without the hint (30.1\%)
and drops only to 24.3\% with the hint at a random turn, so the full reduction requires both the hint and the decision turn.

\paragraph{\textbf{Efficiency and Generalizability}}
\label{sec:size}
The regenerated dialogues add rollouts, so \oursm takes 9.3 hours against at most 8.4 for the baselines,
but it gains the most avg \passk{$k$} per training hour (Table~\ref{tab:time}).
On Qwen3.5-4B (Table~\ref{tab:size}), \oursm also reaches the highest avg \passk{$k$} and the lowest premature rate (24.7\% against 43.5\% to 45.3\%).
With GPT-6 Luna as the user, all trained agents score lower, but \oursm remains the best on both models,
with 36.7 avg \passk{$k$} against at most 25.0 and a premature rate of 21.7\% against at least 44.5\% on Qwen3.5-9B.
On the OOD benchmarks SOP-Bench and BFCL, \oursm scores at most 2.7 points above the best baseline (Table~\ref{tab:main}).
\section{Conclusion}
\label{sec:conclusion}

We study premature handoffs, where customer service agents transfer requests they could have resolved by gathering more information.
\oursb exposes this failure, which existing benchmarks overlook, and shows that high success rates can mask poor autonomous resolution.
\oursm branches failed dialogues at the decision turn with a hint and learns from the alternative continuation.
It reduces premature handoffs while preserving performance on the original $\tau^2$-bench, showing that agents must be evaluated for and trained to avoid premature handoffs.

\begin{acks}
This work was partly supported by the Institute of Information \& Communications Technology Planning \& Evaluation (IITP) grant funded by the Korea government (MSIT) [No. RS-2021-II211343, Artificial Intelligence Graduate School Program (Seoul National University)], and by the Institute of Information \& Communications Technology Planning \& Evaluation (IITP) under the Leading Generative AI Human Resources Development (IITP-2026-RS-2026-25543726) grant funded by the Korea government (MSIT).
\end{acks}

\section{Ethical Considerations}
This study does not involve human subjects or personally identifiable data; all users are simulated, and all benchmarks are publicly available with synthetic records.
Reducing premature handoffs should not discourage handoffs that are needed,
so we encourage deployments to keep a path to a human agent.

\bibliographystyle{ACM-Reference-Format}
\bibliography{Z_bibliograpy/others}

\end{document}